\documentclass[conference]{IEEEtran}
\usepackage{times}

\usepackage[numbers]{natbib}
\usepackage{multicol}
\usepackage[bookmarks=true,hidelinks]{hyperref}

\usepackage{amsmath,amssymb,amsfonts}
\usepackage{graphicx}
\usepackage{capt-of}
\usepackage{booktabs}
\usepackage{array}

\graphicspath{{figures/}}

\newcommand{\vect}[1]{\mathbf{#1}}
\newcommand{\clip}{\operatorname{clip}}
\newcommand{\R}{\mathbb{R}}

\begin{document}

\title{RSSS: Real-to-Sim-to-Swarm for Scalable Vision-Only Elastic Formation Navigation}

\author{%
\authorblockN{%
Shiyuan Yang\authorrefmark{1},
Zhijia Tao\authorrefmark{1},
Borong Zhang\authorrefmark{1},
Zelin Wang\authorrefmark{2}, and
Qingbiao Li\authorrefmark{1}}
\authorblockA{\authorrefmark{1}Faculty of Information Science and Computing, University of Macau, Macau, China}
\authorblockA{\authorrefmark{2}Avant Robotics Co., Ltd.}%
}

\IEEEoverridecommandlockouts
\IEEEaftertitletext{%
    \vspace{-0.8\baselineskip}
    \begin{center}
        \includegraphics[width=0.96\textwidth,height=0.265\textheight,keepaspectratio]{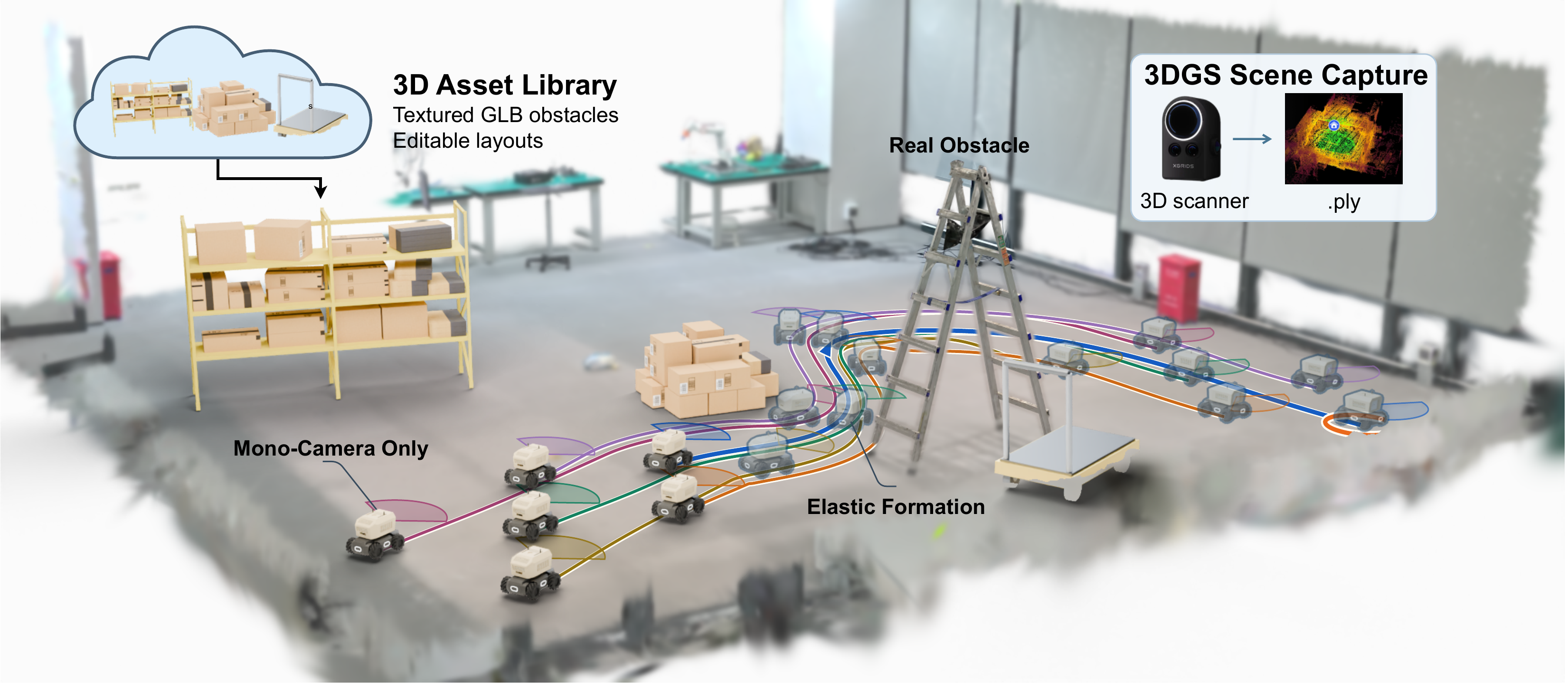}
        \captionof{figure}{Real-to-Sim-to-Swarm framework. The editable 3DGS digital twin combines a reconstructed workspace with 3D assets to generate aligned RGB observations and collision geometry for offline training. At deployment, the leader navigates independently using onboard monocular RGB, while followers use their own monocular RGB and shared-scene matching to estimate relative poses without direct line of sight. A shared recurrent policy trained with asymmetric safe MAPPO uses these visual estimates to detour around obstacles and recover formation.}
        \label{fig:framework}
    \end{center}
    \vspace{0.2\baselineskip}
}

\maketitle

\begin{abstract}
Navigating cluttered, changing workspaces requires robot teams to preserve formation while allowing each member to detour autonomously when its nominal position is blocked. Map-based pipelines depend on range sensors and frequent remapping, whereas learning-based visual methods struggle with multi-robot data scarcity, occlusion-induced tracking loss, and poor team-size scaling. We present RSSS, a strictly vision-only Real-to-Sim-to-Swarm framework for scalable elastic formation navigation. Offline, an editable 3D Gaussian Splatting (3DGS) digital twin randomizes obstacle layouts with consistent visual rendering and collision physics for batched multi-agent training. Online, an independent monocular leader guides modular triangular follower units that infer local traversability and inter-robot relative poses from shared visual features without requiring direct line of sight. A single shared policy trained with safe MAPPO coordinates autonomous detours and formation recovery, paired with a direction-preserving cascade brake that resolves peer conflicts solely through speed modulation. Across 678 simulated closed-loop trials, one frozen policy achieves 79.4\% success (80.0\% on held-out blind layouts, 93.8\% on unseen 3D assets) and generalizes zero-shot up to 9 robots.
\end{abstract}

\section{Introduction}
\label{sec:intro}

Structured workspaces such as warehouses and industrial sites often require robot teams to move cohesively under shifting obstacle layouts. Clutter creates a core tension: obstacles force individual robots to detour autonomously, yet cooperative sensing requires maintaining relative geometry and recovering formation in open space without environmental or peer collisions. Achieving this elastic coordination without an online global map remains challenging.

Geometric planning pipelines rely on LiDAR or depth sensors and repeated remapping whenever floor layouts change. By contrast, visual learning methods avoid explicit mapping but face three bottlenecks: (i) rigid formation tracking conflicts with per-robot autonomy: fixed slots fail when obstacles block nominal positions, while fully independent detours can destroy formation cohesion; (ii) multi-robot closed-loop data are costly to collect, and hand-crafted simulators require substantial remodeling to preserve RGB and collision consistency across changing assets; and (iii) monocular relative-pose estimates often depend on directly seeing neighboring robots, so narrow fields of view (FOV) cause tracking to fail when teammates leave the image, increasing collision risk in clutter.

We address these bottlenecks with a vision-only Real-to-Sim-to-Swarm framework (RSSS, Fig.~\ref{fig:framework}) built around three stages. First, we construct an editable hybrid digital twin by placing diverse 3D obstacles into a reconstructed workspace so that appearance and collision geometry remain synchronized across randomized layouts. Second, this shared scene drives batched reinforcement learning (RL) via Multi-Agent Proximal Policy Optimization (MAPPO) across mixed team sizes. Third, at deployment, an independent monocular leader guides modular triangular follower units, inspired by 3D triangular meshes, that link only local neighbors so the team scales without dense all-to-all communication. Each follower infers local free space and non-line-of-sight relative poses from shared visual features, plans autonomous detours and recovery with one frozen policy, and resolves close-range peer conflicts without deflecting its chosen detour heading.

Our central question is whether a scalable, map-free, monocular RGB-only robot team can achieve elastic formation navigation, balancing formation cohesion with per-member autonomous obstacle avoidance and generalizing without retraining across unseen layouts and larger teams, when trained via an editable real-to-sim pipeline. Our contributions are:
\begin{itemize}
    \item A scalable real-to-sim pipeline whose editable hybrid digital twin combines 3DGS workspace reconstructions with a large library of 3D assets for parallel simulation.
    \item A scalable follower controller trained with mixed-size safe MAPPO, supported by a compact visual stack for traversability, relative-pose estimation, symmetry-aware formation control, and a purely visual direction-preserving cascade brake.
    \item Extensive closed-loop simulation evaluation validating elastic obstacle avoidance, the blind-spot advantage of direction-preserving braking over redirecting filters, and zero-shot generalization to unseen layouts, unseen 3D assets, and larger teams.
\end{itemize}

\section{Related Work}
\label{sec:related}

Existing 3D Gaussian Splatting (3DGS)~\citep{kerbl20233dgs} navigation frameworks target online scene mapping~\citep{pan2025pings} or single-robot visual RL in static scenes~\citep{jia2026gsplayground,zhu2025vrrobo}. They require rebuilding maps when obstacles move and do not support rapid multi-object layout randomization with aligned multi-agent collisions. Unlike static-scene pipelines, our hybrid digital twin adds editable 3D obstacle assets to a fixed 3DGS workspace for scalable multi-agent layout randomization.

Prior elastic formation planners~\citep{li2025deform,jose2026flow} rely on prior maps, range sensors, or accurate relative states and often slow the team behind lagging units. Vision-only swarm methods avoid explicit maps but restrict autonomous detours through direct line-of-sight constraints~\citep{yang2024prloscbs} or focus on open-space flocking~\citep{schilling2021flocking}. Meanwhile, collaborative SLAM~\citep{mcgann2024imesa} requires online map synchronization, 3D foundation models such as MapAnything~\citep{keetha2026mapanything} are too slow and memory-heavy for multi-robot closed-loop control, and standard monocular traversability predictors~\citep{triest2026travsuite} do not separate free space from occluded blind spots. In contrast, our independent-leader framework couples decoupled blind-spot traversability with shared-scene relative-pose matching so followers can detour out of teammate view without losing tracking.

Offline imitation alone compounds errors under closed-loop visual noise~\citep{ross2011dagger}, while unstructured multi-agent policies overfit to fixed team sizes or single-sided layouts. Extending asymmetric actor-critic~\citep{pinto2018asymmetric}, MAPPO~\citep{yu2022mappo}, and DeepSets~\citep{zaheer2017deepsets} with left-right symmetry and staggered trail references lets one policy scale across modular units without retraining. Finally, redirecting safety filters and constrained HJB controllers~\citep{choi2025layeredsafety,wang2026hjbgnn} often steer narrow-FOV robots laterally into unobserved obstacles; our purely visual cascade brake instead resolves peer conflicts solely via speed modulation along vetted detour headings.

\section{Problem Formulation}
\label{sec:problem}

A scalable team of $1+N_f$ planar ground robots ($N_f \ge 1$) operates in a reconfigurable workspace: robot~$0$ is the leader and robots $i\in\{1,\dots,N_f\}$ are omnidirectional followers with poses $\vect{x}_i^t=(\vect{p}_i^t,\psi_i^t)\in SE(2)$ at discrete step $t$ (control step $\Delta t$). A shared goal $\vect{g}\in\R^2$ is only provided to the leader once at initialization. A recursive triangular-unit formation defines each follower's global offset $\vect{d}_i$ and local parent offset $\vect{d}_{\mathrm{loc},i}$ as elastic soft references: followers may deform around obstacles before recovering formation in open space.

\section{Methodology}
\label{sec:method}

\begin{figure*}[!t]
    \centering
    \includegraphics[width=0.96\textwidth]{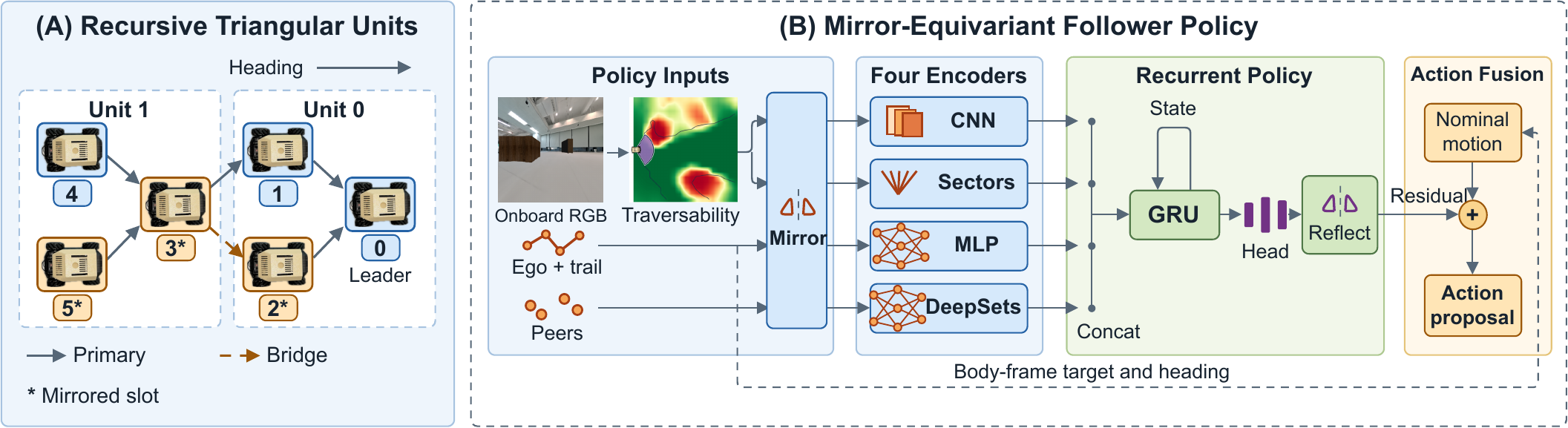}
    \caption{Core topology and follower policy. (a)~Recursive triangular units ($d_{\mathrm{form}}$) expand with $O(N_f)$ primary $p(i)$ and bridge $s(i)$ edges; slots with $d_{\mathrm{loc},i,y}<0$ (marked~$^*$) mirror to the canonical left frame. (b)~The shared follower policy uses mirror gating, four-stream encoding, GRU memory, inverse mirroring, and goal-directed heading control.}
    \label{fig:core_policy}
\end{figure*}

\subsection{Editable Hybrid Digital Twin and Independent Leader}
\label{sec:hybrid_twin}

We composite a static 3DGS workspace reconstruction with editable 3D obstacle assets to randomize layouts and evaluate novel object categories without increasing the Gaussian count. For each camera pose, background 3DGS splats and foreground obstacle meshes are combined via pixel-wise depth and opacity compositing. The same layout specification synchronously defines exact 2D collision footprints for both the workspace background and placed obstacles, while cross-environment layout caching and batched rendering accelerate multi-robot RL.
To avoid throttling large teams behind lagging followers, the leader executes a frozen, independent monocular navigation policy that never slows or waits. Sharing the same frozen DINOv3 backbone~\citep{simeoni2025dinov3}, it navigates from onboard RGB using a policy trained offline with clearance-aware visual imitation and PPO.

\subsection{Invariance-Driven Perception and Scalable Follower Policy}
\label{sec:scalable_policy}

To deploy one frozen policy across arbitrary team sizes under occlusion, we exploit four structural invariances: modular topology, shared visual features, peer permutation invariance, and left-right mirror equivariance (Fig.~\ref{fig:core_policy}).

Followers expand in modular three-robot triangular units at nominal spacing $d_{\mathrm{form}}$ (Fig.~\ref{fig:core_policy}(a)): each unit's left and right wingmen anchor to its unit head, while each subsequent unit's bridge robot connects to the preceding unit through one primary parent edge and one secondary bridge edge, forming a sparse graph $\mathcal{E}$ with $|\mathcal{E}|=O(N_f)$ edges. Every follower encodes its onboard RGB frame once through frozen DINOv3 ViT-S/16 into patch tokens $\vect{Z}_i^t$, feeding two lightweight heads: (1) a co-visible relative $SE(2)$ matcher that applies dual-view soft patch correlation and cross-attention over $(\vect{Z}_i^t,\vect{Z}_j^t)$ for $(i,j)\in\mathcal{E}$ to regress relative planar poses from shared background textures even when predecessors exit the FOV, chaining along the spanning tree and overwriting direct edges to form pairwise matrix $\hat{\vect{P}}$; and (2) a Transformer traversability decoder predicting a robot-centric grid $\hat{\vect{F}}_i^t=(\hat{p}_{\mathrm{free}},\hat{p}_{\mathrm{obs}})$ that separates center feasibility from unoccluded observation support so occluded blind spots are never treated as confirmed free space.

All followers execute a single shared GRU-based recurrent actor $\pi_\theta$ observing $o_i^t$, which combines $\hat{\vect{F}}_i^t$, its local predecessor state, and nearby peer features within interaction radius $R_{\mathrm{peer}}$. To prevent side-by-side wingmen from colliding in narrow passages, the local state includes sibling-ranked visual trail waypoints queried along the estimated predecessor trajectory in ascending order of estimated parent distance, automatically staggering wingmen into single-file queues. Nearby peers are aggregated via DeepSets~\citep{zaheer2017deepsets} for exact permutation invariance across variable team sizes. For right-wing and bridge slots ($d_{\mathrm{loc},i,y}<0$), a canonical mirror gate reflects $\hat{\vect{F}}_i^t$ laterally and negates lateral and yaw inputs before recurrent encoding, then reflects output residuals back into body frame to enforce left-right equivariance. The actor outputs bounded residual corrections $\vect{a}_i^t\in\R^3$ over a nominal tracking command $\vect{u}_{\mathrm{nom},i}^t$ (whose heading blends toward the travel direction to reduce blind sideways motion):
\begin{equation}
    \vect{u}_i^t = \clip_{\vect{u}_{\max}}\!\big(\vect{u}_{\mathrm{nom},i}^t + \rho\,\vect{u}_{\max} \odot \tanh(\vect{a}_i^t)\big),
    \label{eq:residual}
\end{equation}
where $\vect{u}_i^t=(\vect{v}_i^t,w_i^t)$ is bounded by $\vect{u}_{\max}=(v_{\max},v_{\max},w_{\max})$ (translational norm capped at $v_{\max}$), $\odot$ is element-wise scaling, and $\rho$ scales the obstacle-avoidance override.

We train $\pi_\theta$ jointly across mixed team sizes in two stages. Stage~1 warm-starts the actor via behavioral cloning (BC) and shielded DAgger from an offline map expert that falls back to sibling-ranked trails in clutter, yielding a frozen anchor policy $\pi_{\mathrm{BC}}$. Stage~2 fine-tunes the vision-only recurrent actor $\pi_\theta(\vect{a}_i^t\mid o_i^t,h_i^t)$ (with hidden state $h_i^t$) via asymmetric safe MAPPO~\citep{yu2022mappo} paired with a training-only privileged critic $V_\phi(s_i^t)$ observing exact obstacle geometry and true relative states. To reconcile open-space cohesion with elastic obstacle avoidance, reward progress tracks a clearance-modulated effective distance
\begin{equation}
    d_{\mathrm{eff},i}^t = \alpha_i^t d_{\mathrm{nom},i}^t + (1-\alpha_i^t)\min\!\big(d_{\mathrm{nom},i}^t,\, d_{\mathrm{trail},i}^t + \delta_{\mathrm{trail}}\big),
    \label{eq:elastic}
\end{equation}
where $d_{\mathrm{nom},i}^t$ and $d_{\mathrm{trail},i}^t$ are distances to the nominal slot and staggered trail waypoint, $\delta_{\mathrm{trail}}$ is a trail offset, and $\alpha_i^t\in[\alpha_{\min},1]$ decreases smoothly as true obstacle clearance drops (clamping to $\alpha_{\min}$ whenever the nominal slot is occupied). Each follower receives the per-step reward
\begin{equation}
    r_i^t = c_p\,\Delta d_{\mathrm{eff},i}^t - c_s\alpha_i^t d_{\mathrm{nom},i}^t + r_{\mathrm{fov},i}^t + r_{\mathrm{safe},i}^t + r_{\mathrm{term},i}^t,
    \label{eq:reward}
\end{equation}
combining elastic progress ($\Delta d_{\mathrm{eff},i}^t = d_{\mathrm{eff},i}^{t-1}-d_{\mathrm{eff},i}^t$), open-space station tracking, camera alignment ($r_{\mathrm{fov},i}^t$), obstacle/peer clearance and smoothness ($r_{\mathrm{safe},i}^t$), and terminal arrival or collision ($r_{\mathrm{term},i}^t$). Parameters $\theta$ maximize the BC-anchored clipped MAPPO objective
\begin{equation}
\begin{aligned}
    \mathcal{J}(\theta) = \mathbb{E}_{i,t}\Big[&\min\!\big(\eta_i^t\hat{A}_i^t,\,\clip(\eta_i^t,1-\epsilon,1+\epsilon)\hat{A}_i^t\big) \\
    &+ \beta_{\mathrm{ent}}\mathcal{H}(\pi_\theta) - \beta_{\mathrm{bc}} D_{\mathrm{KL}}(\pi_\theta\,\|\,\pi_{\mathrm{BC}})\Big],
\end{aligned}
\label{eq:mappo}
\end{equation}
where $\eta_i^t=\pi_\theta(\vect{a}_i^t\mid o_i^t,h_i^t)/\pi_{\theta_{\mathrm{old}}}(\vect{a}_i^t\mid o_i^t,h_i^t)$ is the probability ratio, $\mathcal{H}$ and $D_{\mathrm{KL}}$ are evaluated on $(o_i^t,h_i^t)$, and $V_\phi(s_i^t)$ minimizes $\mathbb{E}_{i,t}[(V_\phi(s_i^t)-\hat{R}_i^t)^2]$ against return targets $\hat{R}_i^t$ for generalized advantage estimates $\hat{A}_i^t$ with exact-KL acceptance.

\begin{figure*}[t]
    \centering
    \includegraphics[width=\textwidth]{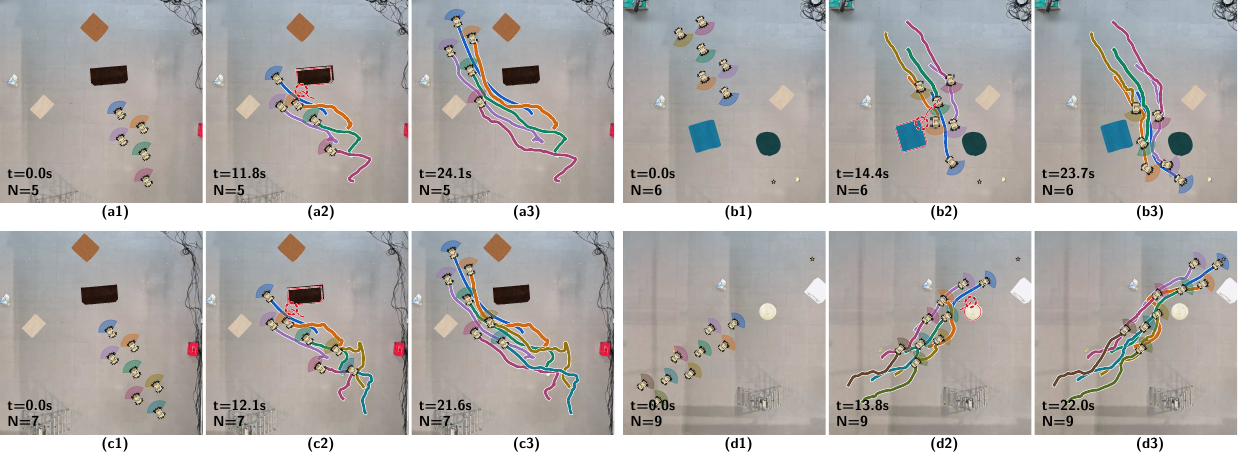}
    \caption{Bird's-eye renderings of the hybrid digital twin show elastic formation in four successful rollouts. The four triplets, (a1)--(a3) through (d1)--(d3), show teams of 5, 6, 7, and 9 robots, respectively; the 5-, 7-, and 9-robot teams are unseen during training. The dashed red circle in the center image marks a follower's rigid nominal slot along the same recorded leader trajectory. Its footprint intersects the outlined mesh obstacle, while the actual follower passes clear. Scaled colored sectors show the camera fields of view.}
    \label{fig:exp_qual}
\end{figure*}

\subsection{Direction-Preserving Dynamic-Order Cascade Brake Shield}
\label{sec:shield}

To resolve peer conflicts without deflecting narrow-FOV robots sideways into blind-spot obstacles, we insert a purely visual cascade-brake shield between $\pi_\theta$ and the actuators. Using only $\hat{\vect{P}}$, read-only leader displacement $\Delta\vect{p}_0$, and candidate follower commands, the shield never alters $\vect{u}_0^t$ or follower headings; it selects only a discrete translational speed multiplier $\lambda_i \in \mathcal{S}$ (ordered from full speed to stop) per follower so every single-step relative swept distance satisfies
\begin{equation}
    d_{\mathrm{swept}}(i,j;\lambda_i,\lambda_j) \ge \min\!\left(d_{\mathrm{margin}},\, \|\hat{\vect{P}}_{i,j,xy}\|\right),
    \label{eq:swept}
\end{equation}
where $d_{\mathrm{margin}}$ is the center-to-center margin (not the contact threshold) and $\|\hat{\vect{P}}_{i,j,xy}\|$ is the estimated planar distance, maintaining separation when clear and forbidding closer approach.

Each step sorts units front-to-back and siblings by ascending estimated parent distance into priority order $\sigma$. Phase~1 scans forward along $\sigma$, assigning each follower the highest speed gear satisfying Eq.~\eqref{eq:swept} against the leader and higher-priority peers within $R_{\mathrm{peer}}$. Because braking a leading follower can induce rear-end conflicts, Phase~2 processes an event-driven queue of violated edges: each violated pair $(a,b)$ with $a\prec b$ steps down $b$'s speed gear (or $a$'s if $b$ is already stopped and $a$ is a follower) and re-enqueues all incident edges of the updated robot. Because a stopped pair trivially satisfies Eq.~\eqref{eq:swept} and every effective update strictly increments the team's gear-reduction sum bounded by $(|\mathcal{S}|-1)N_f$, finite termination is guaranteed in at most $(|\mathcal{S}|-1)N_f$ reductions and $O(N_f^2)$ worst-case complexity.

\section{Experiments}
\label{sec:experiments}

All quantitative results reported here are evaluated in simulation, while physical multi-robot deployment is currently underway (Sec.~\ref{sec:ongoing}). We evaluate our vision-only system, with learned weights fixed, over 678 closed-loop trials per method to assess elastic formation control, collision reduction without disrupting detours, generalization to unseen layouts, assets, and team sizes, and key perception and design choices.

\begin{table*}[t]
\centering
\caption{Closed-Loop Pure-Visual Formation Summary Across All Four Protocols (678 Rollouts per Method). Explicit local planners (Search, MPPI) and our safe MAPPO policy (Ours) share the same frozen visual frontend, trail fallback, and cascade brake (Brk). Failures for our method list follower--obstacle (F), leader--obstacle (L), inter-robot (R), and timeouts (T).}
\label{tab:main_eval}
\footnotesize
\setlength{\tabcolsep}{2.4pt}
\begin{tabular}{@{}lcccccccc@{}}
\toprule
\textbf{Protocol (Team Size)} & \textbf{Tasks} & \textbf{Search+Brk} & \textbf{MPPI+Brk} & \textbf{BC+Brk} & \textbf{MAPPO (Unsh.)} & \textbf{MAPPO+ORCA} & \textbf{Ours (Brk)} & \textbf{Fail (F/L/R/T)} \\
\midrule
Standard (2--9 rob., 7 sizes) & 181 & 107 (59.1\%) & 105 (58.0\%) & 105 (58.0\%) & 128 (70.7\%) & 137 (75.7\%) & \textbf{145 (80.1\%)} & 17 / 13 / 6 / 0 \\
Unseen 3D Assets (2--4 rob.) & 48 & 28 (58.3\%) & 31 (64.6\%) & 22 (45.8\%) & 39 (81.2\%) & 41 (85.4\%) & \textbf{45 (93.8\%)} & 0 / 3 / 0 / 0 \\
Held-Out Blind (64 lay., 2--9) & 401 & 211 (52.6\%) & 212 (52.9\%) & 207 (51.6\%) & 298 (74.3\%) & 301 (75.1\%) & \textbf{321 (80.0\%)} & 36 / 24 / 19 / 1 \\
Large-Swarm Blind (24 lay., 7\&9) & 48 & 8 (16.7\%) & 10 (20.8\%) & 16 (33.3\%) & 22 (45.8\%) & 26 (54.2\%) & \textbf{27 (56.2\%)} & 7 / 8 / 5 / 1 \\
\quad $\hookrightarrow$ \emph{Zero-Shot 9-Robot Blind} & \emph{24} & \emph{3 (12.5\%)} & \emph{5 (20.8\%)} & \emph{8 (33.3\%)} & \emph{11 (45.8\%)} & \emph{13 (54.2\%)} & \textbf{\emph{14 (58.3\%)}} & \emph{3 / 4 / 3 / 0} \\
\midrule
\textbf{All Four Protocols Combined} & \textbf{678} & \textbf{354 (52.2\%)} & \textbf{358 (52.8\%)} & \textbf{350 (51.6\%)} & \textbf{487 (71.8\%)} & \textbf{505 (74.5\%)} & \textbf{538 (79.4\%)} & \textbf{60 / 48 / 30 / 2} \\
\bottomrule
\end{tabular}
\end{table*}

\begin{figure*}[t]
    \centering
    \includegraphics[width=\textwidth]{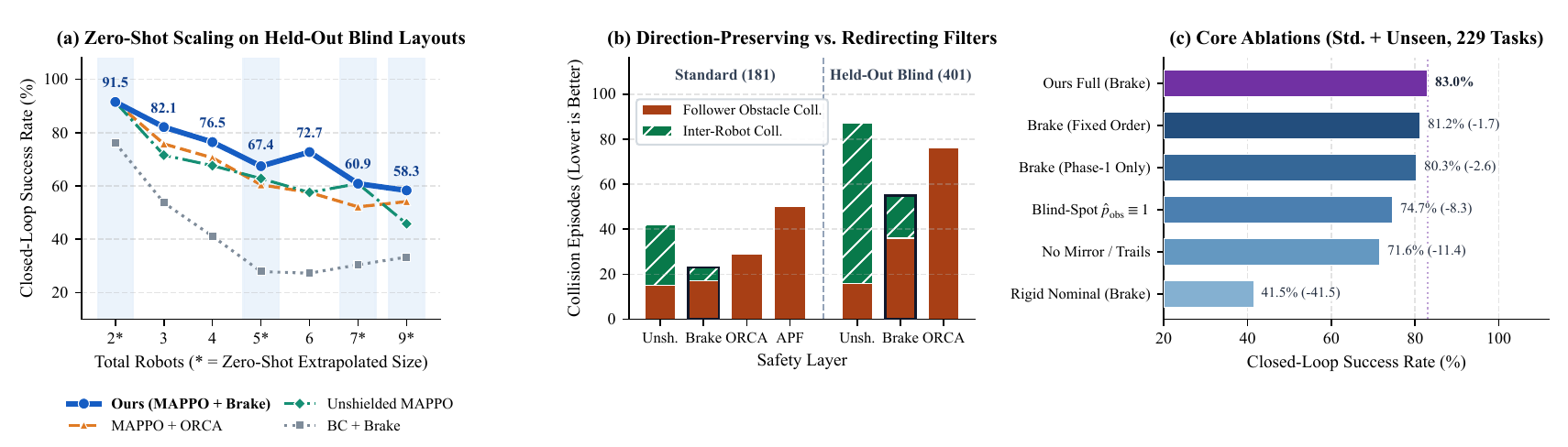}
    \caption{Quantitative closed-loop results. (a)~Zero-shot scaling across 2--9 robots on held-out blind layouts (shaded: unseen sizes; 2--7 robots from Held-Out Blind, 9 robots from Large-Swarm Blind). (b)~Follower--obstacle and inter-robot collision counts for cascade braking, unshielded MAPPO, and redirecting filters (ORCA/APF). (c)~Core pure-vision shield, architecture, and rigid-tracking ablations on Standard and Unseen Assets (229 tasks).}
    \label{fig:exp_quant}
\end{figure*}

\subsection{Experimental Setup and Protocols}
\label{sec:exp_setup}

Each robot has a $0.18\ \mathrm{m}$ collision radius ($0.36\ \mathrm{m}$ inter-robot contact threshold) and a forward $120^\circ$ monocular camera; all experiments ran on one NVIDIA RTX PRO 6000 Blackwell Max-Q GPU. We trained the follower policy on 377 tasks across 128 layouts using only 3, 4, and 6 robots, then froze it and the independent leader across the four protocols in Table~\ref{tab:main_eval}: Standard validation layouts, Unseen 3D Assets with held-out obstacle categories, and Held-Out and Large-Swarm Blind layouts strictly disjoint from training and model selection. All evaluation starts enforce $0.25\ \mathrm{m}$ clearance, and an external judge scores a trial successful if the team remains collision-free and true positions stay inside the goal region after the leader stops (true poses never enter online control).

\subsection{Elastic Formation Control with Per-Member Autonomy}
\label{sec:exp_q1}

Following an independent leader in clutter frequently pushes rigid nominal formation slots into obstacles or narrow gaps, where rigid trackers either collide or stall the team. Using the fixed leader trajectory shared across methods, Fig.~\ref{fig:exp_qual} illustrates representative rollouts across 5 to 9 robots, including three unseen team sizes. Whenever the dashed nominal slot sweeps through a placed obstacle, the affected follower proactively detours around the clear side, staggers with siblings through narrow bottlenecks, and reconverges toward its nominal slot once back in open space. Across leader-feasible trials, more than half encounter blocked rigid slots: zero-residual rigid nominal tracking collapses on these blocked trials with heavy obstacle collisions (Fig.~\ref{fig:exp_quant}(c)), and shielded behavioral cloning degrades sharply, whereas our safe MAPPO policy reliably completes both clear-slot and blocked-slot trials while widening spacing near obstacles and contracting back in open space. On Standard, coupling the leader to pause for lagging followers substantially increases waiting overhead and timeouts in larger teams while lowering success, confirming independent-leader progression with nearly scale-invariant mission duration.

\subsection{Direction-Preserving Braking vs.\ Redirecting Filters}
\label{sec:exp_q2}

Holding the frozen MAPPO policy fixed, we compare no shield, our dynamic-order cascade brake (and ablations without dynamic ordering or Phase-2 propagation), and redirecting APF~\citep{khatib1986apf} and ORCA~\citep{vandenberg2011orca} filters on Standard and Unseen Assets, carrying the stronger ORCA baseline onto the blind protocols (Table~\ref{tab:main_eval}, Fig.~\ref{fig:exp_quant}(b)--(c)). APF and ORCA eliminate peer contact but frequently steer narrow-FOV followers laterally into walls and obstacles outside the forward camera view, trading avoided peer conflicts for severe obstacle crashes. By contrast, cascade braking resolves tight merges solely by modulating trailing speeds along vetted detour headings at sub-millisecond overhead, achieving the highest success across all protocols (Table~\ref{tab:main_eval}). As Fig.~\ref{fig:exp_quant}(c) confirms, removing dynamic sibling ordering or Phase-2 cascade propagation weakens yielding coordination and reintroduces timeouts. In Fig.~\ref{fig:exp_quant}(b), raw blind-test obstacle collisions appear higher for braking than unshielded MAPPO solely due to survivorship: unshielded rollouts often crash into peers early before reaching downstream clutter, whereas on matched rollouts without unshielded peer crashes, braking introduces no extra obstacle collisions while ORCA nearly doubles them.

\subsection{Zero-Shot Layout, Asset, and Scale Generalization}
\label{sec:exp_q3}

We deploy the single frozen policy across all four isolated protocols without retraining (Table~\ref{tab:main_eval}, Fig.~\ref{fig:exp_quant}(a)). On the identical visual frontend and cascade brake, explicit grid-search and MPPI local planners struggle with local traversability noise and coupled multi-unit bottlenecks, falling well behind safe MAPPO while running several times slower. Behavioral cloning similarly degrades on unfamiliar obstacles and longer chains, whereas safe MAPPO maintains orderly staggered queuing and detouring as team size grows (Fig.~\ref{fig:exp_qual}). Held-out blind performance closely matches Standard validation, ruling out layout memorization or checkpoint overfitting, and an independent retraining run with a second random seed reproduces the overall method ranking across all 678 trials. On unseen 3D assets, all failures stem from the frozen leader while followers stay collision-free, and teams up to 9 robots degrade gracefully with almost no timeouts.

\subsection{Visual Perception and Ablations}
\label{sec:exp_closing}

On identical onboard workspace imagery, our co-visible DINOv3 relative-pose matcher achieves substantially lower translation error than MapAnything~\citep{keetha2026mapanything} while running over an order of magnitude faster with far lower memory footprint, preserving accurate relative poses even when predecessors leave the forward FOV and keeping blind-spot false-free traversability predictions minimal. In the architecture ablations (Fig.~\ref{fig:exp_quant}(c)), canonical mirror equivariance and sibling trails eliminate single-sided bias and curb wingman collisions, whereas suppressing observation support ($\hat{p}_{\mathrm{obs}}\equiv 1$) induces optimistic turns into occluded corners. Replacing predicted traversability or relative poses with ground truth confirms near-oracle traversability fidelity and traces residual Standard peer contacts to transient near-range pose noise (though noiseless poses introduce distribution shift).

\section{Ongoing Experiments}
\label{sec:ongoing}

Physical multi-robot experiments are currently underway in the reconstructed workspace to validate sim-to-real transfer of our frozen vision-only policies. Our hardware fleet consists of seven heterogeneous robots: five modified DJI RoboMaster wheeled platforms and two Unitree Go2 quadrupeds. Each robot performs onboard inference on an NVIDIA Jetson Orin using only its forward monocular RGB camera and inter-robot visual feature exchange.

\clearpage
\raggedbottom
\bibliographystyle{plainnat}
\bibliography{references}

\end{document}